\documentclass{article}

\usepackage{arxiv}

\usepackage[T1]{fontenc}
\usepackage[utf8]{inputenc}
\usepackage{lmodern}
\usepackage{amsmath, amssymb, bm, dsfont}
\usepackage[mathscr]{euscript}

\usepackage{graphicx, tikz, tikzscale}
\usepackage{adjustbox, rotating, placeins}
\usepackage[caption=false]{subfig}

\usetikzlibrary{
    arrows, arrows.meta, positioning, shapes,
    backgrounds, patterns, calc,
    decorations.pathreplacing, decorations.pathmorphing
}

\usepackage{array, tabularx, booktabs, colortbl}
\usepackage{algorithm, algpseudocode}

\newcolumntype{Y}{>{\centering\arraybackslash}X}

\usepackage{microtype}
\usepackage{xcolor, contour, soul}
\usepackage[normalem]{ulem}
\usepackage{verbatim, mdframed, tcolorbox}

\usepackage{authblk}

\usepackage[acronym]{glossaries}
\newacronym{dt}{DT}{Decision Tree}
\newacronym{ea}{EA}{Evolutionary Algorithm}
\newacronym{gp}{GP}{Genetic Programming}
\newacronym{llm}{LLM}{Large Language Model}
\newacronym{lr}{LR}{Linear Regression}
\newacronym{ml}{ML}{Machine Learning}
\newacronym{mae}{MAE}{Mean Absolute Error}
\newacronym{mse}{MSE}{Mean Squared Error}
\newacronym{nn}{NN}{Neural Network}
\newacronym{qr}{QR}{Quadratic Regression}
\newacronym{rbf}{RBF}{Radial Basis Function}
\newacronym{svm}{SVM}{Support Vector Machines}
\newacronym{sr}{SR}{Symbolic Regression}
\newacronym{xgboost}{XGBoost}{eXtreme Gradient Boosting}
\newacronym{nll}{NLL}{negative log-likelihood}
\newacronym{mdl}{MDL}{minimum description length}
\newacronym{gpsr}{GPSR}{Genetic Programming-based Symbolic Regression}

\usepackage{hyperref}
\usepackage{orcidlink}

\renewcommand{\headeright}{A Preprint}
\renewcommand{\undertitle}{A Preprint}
\renewcommand{\shorttitle}{The Road to Symbolic Recovery}

\newif\iffinalversion
\finalversiontrue

\hypersetup{
    pdftitle={The Long, Winding and Dark Road to Symbolic Recovery: Are We Selecting in the Right Direction?},
    pdfauthor={Anna V. Kononova, Gabriel Kronberger, Fabricio Olivetti de França, Julia Reuter, Alberto Tonda, Christine Zarges},
    colorlinks=true,
    linkcolor=blue,
    citecolor=blue,
    urlcolor=blue
}

\begin{document}

\title{The Long, Winding, and Dark Road to Symbolic Recovery: Are We Selecting in the Right Direction?}
\renewcommand{\shorttitle}{The Long, Winding and Dark Road to Symbolic Recovery}

\iffinalversion

\author[1]{Anna V. Kononova\,\orcidlink{0000-0002-4138-7024}}
\author[2]{Gabriel Kronberger\,\orcidlink{0000-0002-3012-3189}}
\author[3]{Fabricio Olivetti de França\,\orcidlink{0000-0002-2741-8736}}
\author[3]{Julia Reuter\,\orcidlink{0000-0002-7023-7965}}
\author[4,5]{Alberto Tonda\,\orcidlink{0000-0001-5895-4809}}
\author[6]{Christine Zarges\,\orcidlink{0000-0002-2829-4296}}

\affil[1]{LIACS, Leiden University, The Netherlands\\
\texttt{a.kononova@liacs.leidenuniv.nl}}

\affil[2]{University of Applied Sciences Upper Austria, Digital Campus Hagenberg, Austria\\
\texttt{gabriel.kronberger@fh-hagenberg.at}}

\affil[3]{Federal University of ABC, Santo Andre, Brazil\\
\texttt{\{folivetti,julia.reuter\}@ufabc.edu.br}}

\affil[4]{Université Paris-Saclay, INRAE, Applied Mathematics and Computer Science -- Paris-Saclay (UMR 518 MIA-PS), France\\
\texttt{alberto.tonda@inrae.fr}}

\affil[5]{CNRS, Complex Systems Institute of Paris Ile-de-France (UAR 3611 ISC-PIF), France}

\affil[6]{Aberystwyth University, United Kingdom\\
\texttt{chz8@aber.ac.uk}}

\else

\author{Anonymous Authors}

\fi

\date{}

\maketitle

\begin{abstract}
Symbolic Regression (SR) is one of the most widely used applications of Genetic Programming (GP), able to find human-interpretable, closed-form equation models starting from training data. Modern SR algorithms typically deliver several equations instead of just one, with each candidate being a different compromise between error (fitting the training data) and complexity (equation size), following the idea that more complex equations might show a better fit but generalise less, or be more difficult to understand for human experts. In this paper, we argue that metrics used to evaluate both error and complexity in SR are not well-aligned with the quality measures that are later used to assess success. This means that the search for solutions could be misguided, and therefore inefficient. We support our reasoning showing how (i) evaluating difference in error between expressions can be performed at different abstraction levels, each one with advantages and drawbacks; (ii) complexity is usually arbitrarily defined, and difficulty of interpretation can be heavily domain-dependant; and (iii) managing multiple conflicting objectives is not straightforward and 
different approach to aggregating objectives leads to different evolvability of solutions. For each item, we also present recent developments in SR research which, in our opinion, are progressing in the right direction to eventually solve the inconsistencies we describe.

\end{abstract}

\section{Symbolic Regression}
\gls{sr} is a \gls{ml} technique whose goal is to find equations which best fit a target variable in a given dataset. More formally, let $\mathcal{F}$ be the set of all valid mathematical expressions that can be generated by a grammar composed by mathematical operations such as $\{+,-,\times,\div,\sin,\cos,\exp,\dots\}$, features $\{x_1,\dots,x_d\}$ and constants $\{c_1, \dots , c_n\} \in \mathbb{R}$. Given a dataset $\mathcal{D}=(X, \mathbf{y})$ with $\mathbf{y}$ a vector of $m$ target values and $X$ the $m \times d$ matrix of observations of the features $(x_{i,1},\dots,x_{i,d})^\top \forall_{i=1\dots N}$, the objective of \gls{sr} is to find an expression $f^* \in \mathcal{F}$ for which some objective function $\mathcal{L}(f^*(X), \mathbf{y})$ is minimal. 

SR is often approached using genetic programming (GP) that starts with a randomly generated population of solutions that goes through the repeated process of sampling from the population, applying modification operators (i.e., crossover and mutation), reinserting the solutions in the population, and iterating until a certain stopping criteria is reached.
Notable examples of such approaches are Operon~\cite{burlacu_operon_2020}, PySR~\cite{Cranmer2023}, EPLEX~\cite{lacava2016epsilonlexicase}, GP-GOMEA~\cite{virgolin2021improving}, GSGP~\cite{moraglio2012geometric,castelli2015geometric} implemented in the GPOL library~\cite{bakurov_general_2021}, Bingo~\cite{randall2022bingo} and DEAP~\cite{de2012deap}.
Besides GP, various SR frameworks have been propose in the literature, such as Bayesian approaches (e.g., using Markov-Chain Monte Carlo or Sequential Monte Carlo sampling~\cite{guimera_bayesian_2020},~\cite{bomarito_bayesian_2026}) which return a set of high-likely solutions, exhaustive approaches~\cite{bartlett_exhaustive_2024,Kammerer2020} which enumerate the whole set of symbolic expressions, and LLM-based approaches~\cite{Shojaee2024,Grayeli2024,Rossetti2026} that often apply an iterative process of prompt refinement and integrate prior knowledge to guide the search.

The sufficiency requirement of \gls{gp} \cite{Koza1992} states that the function and terminal sets must be sufficient to build an acceptable solution to the problem. A related distinction relevant to the goal of symbolic recovery is between the $\mathcal{M}$-closed and $\mathcal{M}$-open settings in Bayesian model selection \cite{Bernardo1994}. In the $\mathcal{M}$-closed setting, the assumption is that there is a ground truth generating function in $\mathcal{F}$ that can be discovered by GP, while in the $\mathcal{M}$-open setting we assume that the underlying process is too complex or cannot be described as a closed form using the operators in the function set. 
Here, we focus on the $\mathcal{M}$-closed setting in which \emph{symbolic recovery} can be used as a well-defined success criterion. 
Improvements to increase the probability of \emph{symbolic recovery} carry over partially to $\mathcal{M}$-open where we expect to find either better solutions or to find them more efficiently.

The objective functions used to guide search-and-score algorithms to \gls{sr}, such as \gls{gp}, are usually a function of the \emph{training error} between a candidate model $\hat{f}$ predictions and the target values $y$, such as \gls{mse}, \gls{mae}, or \gls{nll}. Modern \gls{sr} frameworks typically employ a multi-objective approach with \emph{expression length}, as a second criterion, returning a Pareto front of equations, each one a different compromise between error and length, and leaving the final choice to the user. This idea is particularly effective for compensating for \emph{overfitting}, the tendency of the \gls{ml} algorithm to learn models that reduce error on the given dataset, but that do not generalise well to unseen data from the same phenomenon.
Particularly for \gls{sr}, overfitting can be correlated with the length of the equation and the number of fitting parameters, i.e., with increasing number of parameters, the model gains flexibility to fit the data and, in the case of overfitting, also the noise.

\emph{Symbolic recovery} means that the ground truth expression from which data was generated has been recovered. The \emph{symbolic recovery} rate is the fraction of independent GP runs, in which the ground truth expression, or an equivalent form, has been found as the best solution, and is an estimate for the probability of a GP run to return the ground truth expression. Note, that we can only measure symbolic recovery rate if the solution is known. However, if we design an algorithm that has high symbolic recovery rate for solved problems, we can assume that it should also have a high probability of finding the unknown data-generating expression, if it exists in the search space. 

An issue with measuring symbolic recovery is that mathematically equivalent forms should also be recognised and determining mathematical equivalence is a non-trivial problem~\cite{Davenport2002}. 
Equivalence in \gls{sr} means that there exist various models in the genotype that map to the same model through symbolic simplification, for example $\log(\exp(x))$ simplifies to $x$.
Classic symbolic simplification, for example with the \texttt{sympy} library in \texttt{python}, does not guarantee the simplest equivalent representation of an expression~\cite{defranca2023reducing}, influenced by the order in which simplification rules are applied.
Another issue is how to handle fitting parameters or constants: with noisy and limited data, the constant values of the ground-truth expression cannot be recovered exactly. This could lead to near-equivalences where the expression would simplify to the ground-truth if the constant values were correct, incorrectly dismissing some expressions during the evaluation of recovery rate.

Typically, the quality of SR solutions is assessed along two axes (e.g., see \cite{Schmidt2009}): \textit{predictive error} on future observations and \textit{model complexity}, whereby predictive error can only be estimated at training time from the available limited data, and model complexity can be subjective. 
In other words, there is no general agreement in the literature as to when an expression is considered to be complex.
Instead, SR typically employs measures that are associated with complexity.
The expression length or the number of nodes of the corresponding expression tree are often used as complexity measure, but whether the resulting value meaningfully captures the complexity of the represented function remains questionable.
For example, the expression $\sin{(\theta_0 x_0)}$ has a smaller node count than $\theta_0 x_0 + \theta_1 x_1$, but the latter is could be considered less complex than the former.

At training time, the accuracy on the available dataset can be used as an estimate for predictive error but must be balanced with model complexity to prevent overfitting. 
Therefore, the relevant quality measures are replaced by two \emph{conflicting search drivers}, that are either combined into one objective (accuracy with a penalisation on complexity), sorted on importance (lexicographic selection where selection happens in strict sequence according to the importance of measures), or considered in a true multi-objective fashion (seeking a set of expressions representing trade-offs between the measures). 

The two objectives, training error and expression length, are intended as search drivers for the evolutionary selection mechanisms acting on the evolving population~\cite{PrugelBennett2010} to steer heuristic search towards promising regions of the search space. 
At the end of the search process, the algorithms return a set of expression from which one must be either selected by the user or automatically using \gls{sr} \emph{model selection criteria}.
For example, the popular SR library PySR~\cite{Cranmer2023} employs an evolutionary search primarily driven by training error, while also accounting for expression complexity via flexible constraints and penalties. 
The final model, however, is selected from a set of Pareto non-dominated solutions representing different trade-offs between training error and complexity, which is maintained by the library as the hall of fame. 
Similarly, Operon \cite{burlacu_operon_2020} uses, as the default, multi-objective optimisation of training error (MSE) and node count, and provides multiple model selection criteria to select an expression from the final Pareto front.
These include the \gls{mdl}, which uses a model complexity measure based on the number of parameters and unique symbol count, instead of the node count, and the likelihood as error/quality measure instead of MSE.
As a consequence, the model selection criteria used by SR systems do not necessarily correspond to the search drivers. 
Here, we argue that measures for both, error and complexity, as they are currently used in the field, are \textbf{problematic}, as they are not well-aligned with the quality measures that are later used to assess symbolic regression solutions. 
This means that the search for solutions in SR can be misguided and therefore inefficient~\cite{kronberger2024inefficiency}. 
Below, we lay out our reasoning in more detail. 

\section{Predictive accuracy vs symbolic recovery}
In \gls{gpsr}, an aggregate of the error on the training set $\mathcal{D}$, such as $MSE(\hat{f})=\sum_{i=1}^S(\hat{f}(\mathbf{x}_i)-y_i)^2/S$ is often used as a \textit{search driver}. The \gls{gp} community has long suggested exploiting the \emph{semantics} of a candidate model instead~\cite{moraglio2012geometric,Hrvati2026}: given a model $\hat{f}$, its semantic vector $\mathbf{\hat{y}} \in \mathbb{R}^S$ is represented by the single predictions for each sample in $\mathcal{D}$, $\mathbf{\hat{y}}=(\hat{f}(\mathbf{x}_1),\dots,\hat{f}(\mathbf{x}_S))$. Semantic vectors provide much richer information than aggregate metrics, and make it possible, for example, to distinguish the behaviour of two different models with the same aggregated error. Still, the high dimensionality of semantic vectors makes them non-trivial to exploit for selection, even though alternatives such as lexicase~\cite{helmuth2015solving} and $\epsilon$-lexicase~\cite{lacava2016epsilonlexicase} selection have proven to be effective. An alternative to a purely semantics-based search is to decouple the search for symbolic expressions from the numerical optimisation of their coefficients, as demonstrated by Antonov et al.~\cite{Antonov2024} using functional analysis.

Evaluation of \textit{similarity} between candidate solutions is typical for \glspl{ea} -- interestingly enough, versions of \gls{ea} are available which do not require an objective function but only order relation for any two solutions \cite{Jakowski2008} -- which generally benefit from maintaining a diverse population of candidate solutions~\cite{squillero2016divergence,de2023fighting}. In the case of \gls{sr}, however, measuring diversity is not trivial: diversity can be assessed at the level of (i) the internal tree-based representation (genotype), (ii) the equations (phenotype), (iii) the semantics (as previously described), and (iv) the aggregate error, for example \gls{mse}. 
Assessing similarity for (i) and (ii) is not straightforward, and deserves a more in-depth discussion. 

Measuring differences between two expression trees can be tackled with specialised distance metrics, such as the tree edit distance~\cite{tai1979tree}, which generalises the string edit distance of Levenshtein~\cite{levenshtein1966binary} to labelled trees. 
It was first used in \gls{gp} to analyse the syntactic effect of genetic operators~\cite{oreilly1997using}, and a normalised variant has more recently been proposed as an evaluation metric for \gls{sr}, which compares the predicted to the ground-truth expression~\cite{matsubara2022rethinking}.
While in the generic case computing Levenshtein distance is NP-hard~\cite{zhang1992editing}, \gls{sr} trees are only partially unordered (due to commutative operators), so approaches like canonicalisation make it possible to employ polynomial-time comparison algorithms, such as~\cite{demaine2010anoptimal}, which can compute distance in $O(n^3)$ for ordered trees; cheaper approximations of structural similarity specific to \gls{gp} have also been proposed~\cite{ekart2000ametric,gaudesi2014universal}, as computing these metrics takes time which could be otherwise used to evaluate more candidate solutions. 

When acting in phenotypical space for \gls{sr}, comparing equations is even more difficult: Assessing the equivalence of arbitrary expressions is non-trivial and can be undecidable depending on the allowed operators in the function set~\cite{richardson1969some}. The technique called \emph{equality saturation} possess termination guarantees of determining equivalence depending on the set of equivalence rules~\cite{willsey2021egg,defranca2023reducing}. 
Also, as the dataset $\mathcal{D}$ for the training is finite, it can be fit exactly by infinitely many functions~\cite{bellman1970onstructural}, an issue that \gls{sr} researchers are aware of~\cite{de2023fighting}. 

\paragraph{Recovery of the true function is not generally identifiable.} 
Symbolic recovery in the $\mathcal{M}$-closed setting is limited by the number of observations, the noise level, and the complexity of the ground truth model~\cite{FajardoFontiveros2023}.
On noiseless data, we can assume that the true data-generating function or an equivalent representation perfectly predicts the observations in the test set, i.e., has a test MSE of $0$. 
Due to a limited number of observations in the dataset, it is possible that other functions, which are not the true data-generating function or one of its equivalents, achieve the same test error. 
Under noise, however, even the true generating function will attain a certain error on the train and test sets. 
The expected MSE in the presence of additive Gaussian noise $\epsilon = \mathcal{N}(0,\sigma^2)$ is equal to the variance $\sigma^2$.
A function that achieves significantly lower MSE values than $\sigma^2$ is likely overfitting the training data and thus learning the noise.
Conversely, many functions other than the true one can attain an error close to $\sigma^2$. 
Prediction accuracy alone can thus no longer distinguish whether the function is the true data-generating one (e.g., encountered in~\cite{lacava2021contemporary,reuter_unit-aware_2024}).
To further complicate the process of identifying the true data-generating expression, the variance $\sigma^2$ of the noise is typically unknown for real-world datasets. 
Without it, there is no reference level against which an observed error can be judged. 
This motivates selection criteria that do not rely on prediction error alone but also account for model complexity. 

Next to the noise problem, the question of equivalence complicates the assessment of symbolic recovery. 
As pointed out above, a single expression admits many syntactically distinct representations, and comparing an obtained expression only to a single ground-truth on the phenotype level is prone to errors. 
For equation recovery benchmarks, equivalence is therefore approximated, either symbolically, by checking whether the difference or ratio of the two expressions simplifies to a constant, or numerically, by comparing their predictions on randomly sampled points. 
The first approach can miss equivalent pairs that the simplifier fails to reduce, whereas the second can accept non-equivalent pairs that happen to output the same values for the sampled points~\cite{kahlmeyer_erbench_2026}.
The reported recovery rates in benchmarks for SR thus depend on the chosen procedure.
Crucially, however, any measure for symbolic recovery requires the ground truth, and can therefore only be computed at the end of a run on benchmark problems with known ground-truth solutions. 
Therefore, it serves only as an external measure of success, rather than as a criterion that can guide the search.

\subsection*{Relevant developments in the GP/SR research} 
Recent work addresses these problems from several directions. 
Equality graphs store expressions together with their equivalent forms, which frees GP from re-evaluating equivalent candidates~\cite{de2025improving,10.1098/rsta.2024.0597}, and can help to compare a discovered expression to various equivalents of the ground truth expression.
Locality-sensitive hashing enables cheap inexact simplification during evolution~\cite{imai2024inexact}, which helps to overcome the limitations of pure symbolic simplification. 
Selecting by description length rather than error alone makes the model selection procedure more robust to noise~\cite{bartlett_exhaustive_2024,Kronberger2026}, while selection criteria based on domain knowledge, such as shape constraints~\cite{winkler_shape-constrained_2024} or unit constraints~\cite{reuter_unit-aware_2024}, add a layer of information next to error and complexity. 
Moreover, an increasing awareness in the SR community about uncertainty quantification can be observed~\cite{reuter_are_2026}, which addresses both issues discussed above. 
With respect to predictive accuracy, estimating the noise level next to the predictions provides a reference against which the remaining error can be compared.
With respect to symbolic recovery, uncertainty over the parameters and expression structure reveals whether the data support a single expression or whether several competing expressions are equally supported, in which case recovering the true function from data alone is impossible.
Kahlmeyer et al.~\cite{kahlmeyer_erbench_2026} propose a new SR benchmark suite that explicitly evaluates symbolic recovery rather than in-domain accuracy.
Their approach combines symbolic and numerical equivalence checks. 
Nevertheless, the criteria available during the search remain only \emph{proxies for recovery}.

\section{Complexity of symbolic expressions}
Following the principle of parsimony, \gls{sr} aims to favour less complex expressions. However, evaluation of the complexity of a symbolic expression comes with a number of issues. 

\subsection{Defined arbitrarily}
Expression complexity in \gls{sr} is typically quantified using structural measures, such as the number of nodes or operators in the expression tree, or its depth. Although these measures are mathematically well-defined, their ability to capture meaningful properties of symbolic expressions is questionable. In particular, \cite{kacprzyk2025} demonstrate that conventional structural complexity measures, such as expression length and tree depth, fail to capture the difficulty of performing particular mathematical analyses on symbolic expressions.
Several different complexity measures for tree-based \gls{gpsr} have been discussed in \cite{KommendaThesis}.

\subsection{Dependence on symbolic representation}
The language in which a mathematical model is expressed determines the expression complexity, and as such, complexity depends on the chosen representation of an expression. 
Mathematically equivalent expressions may have different tree sizes, and transforming expressions into canonical forms to enable meaningful comparisons is not always computationally feasible. More fundamentally, since introducing a new primitive can arbitrarily reduce the structural complexity assigned to a family of expressions without changing the represented functions, complexity rankings cannot generally be expected to remain invariant across symbolic languages. Consequently, measured complexity reflects not only properties of the represented relationship, but also design choices encoded in the symbolic language. 

\paragraph{Primitive sets and hidden complexity.}
The choice of primitive set determines which mathematical operations are available to the search and how their complexity is measured. For example, $x^3$ and $x\cdot x \cdot x$ represent the same function but may have different node counts. Operators can therefore serve as shortcuts, allowing the search to use mathematical operations without having to discover their internal structure. When the primitive set includes sophisticated operations, such as matrix decompositions, matrix inversion or differentiation \cite{Keijzer2001,
    Weatheritt2016,Weatheritt2017,Wang2022,
    Oh2023,
    Cohen2024,
    Karaseva2022}, 
treating each operation as a single node can obscure substantial complexity encapsulated within that operation.

Beyond their effect on measured complexity, primitive sets also influence the \textit{evolutionary search} itself. By encoding prior mathematical knowledge about the problem, high-level primitives introduce an \textit{inductive bias} towards expressions containing the supplied operations. This can facilitate symbolic discovery and improve search efficiency without necessarily reducing the complexity of the represented functions.

These effects have implications for \textit{comparing SR methods}. Algorithms employing different primitive sets may receive different amounts of prior mathematical knowledge, even when evaluated using the same node-count complexity measure. Consequently, a lower measured complexity does \textit{not} necessarily indicate that an algorithm has discovered a simpler mathematical relationship: it may instead reflect the availability of operations that encapsulate substantial complexity. Comparisons based on structural complexity must therefore account for differences in the primitive sets and the mathematical knowledge they provide.

\paragraph{Modularity.}
Complexity is related to modularity. If a sub-expression is used multiple times, it can potentially be extracted in the form of an (automatically defined) function, with the effect of compressing the model structure. 
Modular forms with semantically interpretable modules can reduce the perceived model complexity, as they allow the model to be understood piece-wise~\cite{harrison_thinking_2025}, even though this theory remains to be verified with user studies. 

\paragraph{Operator arity.}
Expression-tree size also depends on the arity of the operators used. For a fixed number of operators, expressions containing predominantly binary operators have more nodes than those containing predominantly unary operators, since additional operands introduce further nodes into the tree. Consequently, node-count complexity implicitly favours lower-arity operators, regardless of their mathematical or computational complexity. Whether such an arity-dependent measure meaningfully reflects expression complexity remains questionable.

\paragraph{Computational complexity.}
Node count does not account for the computational efficiency of evaluating an expression. This becomes particularly relevant when expressions contain matrix, tensor or differentiation operators, whose computational requirements can vary substantially depending on the operation, operand dimensions and implementation. Moreover, such operations may benefit from highly optimised or parallelised implementations, making their actual computational cost difficult to infer from their symbolic representation. Consequently, structural complexity cannot serve as a general-purpose measure of computational complexity.
    
\paragraph{Algebraic simplification.}
    Despite the selective pressure towards simpler expressions in the multiobjective setting in SR, the final Pareto front can still contain expressions not in their simplest form. Consequently, the front may contain two or more of the same expression occupying different trade-offs of complexity and accuracy.
    Kahlmeyer et al.~\cite{Kahlmeyer2024} also highlight the importance of representation, showing how algebraically equivalent expressions can have different sizes and how expression DAGs can provide more compact representations by sharing common subexpressions.
    The benefit of simplifying the expressions during the evolutionary process or as a post-hoc step is currently still \textit{inconclusive}.
    For example, in~\cite{de2025improving}, the authors propose an algorithm that always works with the simplest form of the generated expression on the Pareto front, with positive results when compared to the state-of-the-art.
    In both~\cite{imai2024inexact,banzhaf2024nature}, the authors perceive some mixed benefits when working only with the simplified form, sometimes leading to faster convergence.
    Finally, in~\cite{defranca2023reducing}, the authors notice that it is beneficial to allow a post-hoc simplification process in the final solution set, to reduce the number of redundant fitting parameters and achieve better stability in the fitting process. 
    Mathematically equivalent expressions can have different structural complexities, and algebraic simplification does not necessarily reduce expression-tree size. As discussed in \cite{Fox2024}, symbolic simplification and canonicalisation can either increase or decrease measured complexity, potentially altering the accuracy--complexity Pareto frontier (see also Section~\ref{sect:multiple}). 
These observations highlight the need to select the solution representation and complexity measure consistently. 

\paragraph{Theoretical complexity measures.} Kolmogorov complexity measures the complexity of a (bit)string through the length of a shortest program that is required to re-produce the string~\cite{Kolmogorov1968,LiVitanyi2019}. As such, it is related to compression of information: A string that has no apparent pattern seems random and has high Kolmogorov complexity, as it requires a long program to reproduce the string. A string which exhibits clear regular patterns can be compressed well, allowing a shorter program. Unlike structural complexity measures, Kolmogorov complexity is \textit{invariant} under changes between universal description languages up to an additive constant, providing a more general notion of complexity than expression-tree size. Although both concern simplicity, there is no guarantee that expression-tree size reflects the shortest possible description of the represented function.

Conceptually, Kolmogorov complexity is directly applicable to \gls{sr}, as it provides a measure grounded in algorithmic information theory to quantify the complexity of the predicted values in combination with the prediction model. A target vector that can be predicted well by a program (model) has small complexity. However, the model itself must capture some patterns in a compressed form to be useful. Truly random values cannot be predicted or compressed by a model. 
Unfortunately, Kolmogorov complexity is \textit{uncomputable} in general~\cite{LiVitanyi2019}. Moreover, its exact value depends on the chosen \textit{universal machine}, although this dependence is bounded by an additive constant. 

\gls{mdl} selection in \gls{gpsr} uses an \textit{approximation} of Kolmogorov complexity for model selection. The codelength is the length required for encoding information given a predefined code. The description length of a model is the sum of the codelength of the errors of the model and the codelength of the model. The model with minimal description length is preferred. Models which have large errors require a longer codelength for the first part, while accurate but complex models require a longer codelength for the second part. This has been used successfully in combination with exhaustive symbolic regression~\cite{bartlett_exhaustive_2024} and multi-objective \gls{gpsr}~\cite{Kronberger2026}. However, MDL requires specifying an encoding for \gls{sr} models and their residuals, making the resulting complexity assessment dependent on the chosen coding scheme and modelling assumptions.

Another, frequentist measure for model complexity, Vapnik-Chervonenkis dimension, has been discussed for \gls{gpsr} in \cite{Chen2019}. However, there are \textit{unresolved issues} in the computational efficiency of approximating the VC-dimension for \gls{gpsr}, and it is curently under-researched.

\subsection{Similarities with black-box complexity}
Observations similar to the ones made above have been also made in the black-box complexity literature. Droste, Jansen and Wegener~\cite{DrosteJansenWegener2006} note that unrestricted black-box complexity may substantially underestimate problem difficulty, because it accounts only for the number of fitness evaluations while ignoring arbitrary computation performed between queries. Consequently, even NP-hard optimisation problems can exhibit small black-box complexity. The authors further demonstrate that complexity estimates may depend strongly on how a problem is modelled. For the single-source shortest-path problem, the authors demonstrate that different formulations of the same optimisation task lead to dramatically different black-box complexity results. The difference is not caused by a change in the underlying problem, but by the information revealed through each fitness evaluation. This illustrates that complexity may be a \textit{property of a particular problem formulation} rather than a property of the underlying optimisation problem itself. Taken together, these observations suggest that complexity measures should be interpreted carefully: they do \textit{not} necessarily capture an intrinsic property of the problem itself, but rather of the problem \textit{together} with the modelling assumptions embedded in the complexity measure. More generally, black-box complexity theory has shown that complexity assessments depend fundamentally on the information and modelling assumptions available to the algorithm~\cite{Doerr2020}.

\begin{table}[!tb]
\centering
\caption{Comparison of Black-box complexity and Symbolic Regression complexity\label{tab:bbcomplexity}.}
\begin{tabular}{p{0.45\textwidth}p{0.01\textwidth}p{0.45\textwidth}}
\toprule
\textbf{Black-box complexity} && \textbf{Symbolic Regression complexity}\\\midrule
The measured resource is the number of queries. Computation performed between queries is ignored. && The measured resource is expression structure (node count, depth, description length). Complexity hidden in primitives is ignored. \\\midrule
Complexity may underestimate actual problem difficulty because relevant effort is excluded from the measure. && Complexity may underestimate the structure required to express a relationship because relevant structure is hidden in the representation.\\\midrule
Complexity estimates depend on how a problem is formulated and what information is revealed to the algorithm. && Complexity estimates depend on the symbolic language, primitive set and abstractions used to represent expressions.\\\midrule
Identical optimisation problems may exhibit vastly different complexity under different models. && Identical functional relationships may exhibit vastly different complexity under different primitive sets.\\\midrule
Complexity should be interpreted relative to the modelling assumptions underlying the measure. && Expression complexity should be interpreted relative to the representational framework and primitive set.\\\bottomrule
\end{tabular}
\end{table}
These parallels reinforce the concerns raised earlier about complexity assessment in symbolic regression. In both cases, complexity depends partly on what the underlying framework makes available to the algorithm without accounting for it explicitly. For \gls{sr}, this raises the additional question of how much of a discovered mathematical relationship can be attributed to the search algorithm, rather than to the knowledge already encoded in its primitive set. 

Table~\ref{tab:bbcomplexity} illustrates similarities between two cases.

\subsection*{Relevant developments in the GP/SR research}
While the arbitrary definition of ``complexity'' leads to various disadvantages as discussed previously, the PySR framework~\cite{Cranmer2023} allows users to define a problem-dependent complexity for each operator, which helps to steer the search towards desirable solutions based on domain knowledge.

A potentially effective way of simplifying to the smallest expression-tree size is the equality saturation~\cite{willsey2021egg}, which repeatedly applies equivalence rules to the current set of equivalent expressions until the set remains unchanged, thus reaching saturation.
While achieving saturation is impractical, one can settle with a large enough set of equivalent expressions.
The use of equality saturation was already explored in multiple papers. In~\cite{defranca2023reducing}, the authors used this concept to remove redundant fitting parameters, making the fitting process more stable.
Equality saturation was integrated into the search, as in~\cite{de2025improving,10.1098/rsta.2024.0597} to ensure that evaluation, perturbation, and storage in the Pareto front all use the smallest representation.

Modularity is automatically stimulated in graph-based representations, such as in~\cite{cussat2026interpretability}, since they encode the solution as a graph of fixed and limited size, pressuring the search toward reusable structures.
While in tree-based GP this is still unexplored, in~\cite{10.1145/3712256.3726385} the authors proposed a post-hoc tool for symbolic regression capable of identifying two types of modularity: a strong modularity, where the constants are the same between repeated structure, and weak modularity, where the functional form is the same but with different constant values.

The notion of structural complexity of a model is related to prior probabilities over model structures. A preference towards shorter and less complex models can be expressed by assigning higher prior probability to those forms relatively to more complex forms.  The $k \log n$ penality used in the MDL criterion in AI Feynman~\cite{Udrescu2020} and exhaustive symbolic regression stems from assuming a uniform probability over strings of length $k$ consisting of $n$ distinct symbols~\cite{Bartlett_priors}.
This however assigns the same penalty to forms such as $\sin(\sin(x + y))$ and $\sin(x) + \sin(y)$ which have the same length and symbol sets. The former expressions with nested $\sin$-functions could however be considered as atypical and more complex. Multiple authors have looked into learning priors from known equations that put more weight on equation structures that are more natural, e.g., to put less weight on deeply nested structures~\cite{guimera_bayesian_2020,Bartlett_priors,Constantin2026}. 

In~\cite{imai2025call}, the authors suggest different benchmarking measurements to compare \gls{sr} algorithms, including the measured energy consumption of each \gls{sr} implementation within a full run of the search.
This measure can potentially be adapted to evaluate the computational complexity of an expression by measuring it during its evaluation on a dataset.

In~\cite{ofria2026tips}, the authors advice according to their own experience with SR and established ideas according to the literature.
They suggest to use the smallest primitive set necessary to create expressive expressions while avoiding bloat, and to employ representations that allow \gls{gp} to manipulate building blocks toward better solutions.

\section{Managing multiple objectives}\label{sect:multiple}
The \gls{gpsr} success rate can be strongly affected by evolutionary mechanisms that do not immediately improve model quality objectives but are necessary to find good solutions in the long run. 
\gls{gpsr} relies on having a pool of genetic diversity which allows to assemble better solution candidates from existing ones. 
Selecting solution candidates with the best errors too strongly may reduce diversity too quickly and reduce success probability in the long run. 

Another mechanism is evolvability, which defines how easy it is to move from a certain solution to a better one through crossover and mutation operators.
The capability of \gls{gpsr} to find good solutions is often tied to neutrality~\cite{hu2025neutrality} that allows a multitude of perturbations that does not affect the semantics too strongly.
This allows the accumulation of multiple dormant genotypic changes which only have a positive effect after a sequence of perturbations. 
Reducing model complexity too strongly may prevent this effect and reduce evolvability. 

Different \gls{gpsr} systems use different approaches to trade-off multiple objectives and allow diversity and evolvability. 
The following general approaches can be distinguished, together with popular \gls{sr} libraries that used them:
\begin{enumerate}
    \item Single-objective search with elitism (GP-GOMEA~\cite{virgolin2021improving}, gplearn~\cite{stephens_gplearn}); 
    \item Single-objective search with a multi-objective Pareto archive (PySR~\cite{Cranmer2023});
    \item Multi-objective via Pareto or alternating tournaments (DataModeler~\cite{Haut2025});
    \item Multi-objective search with elitism (Operon~\cite{burlacu_operon_2020}, SBP-GP~\cite{sbpgp}); 
    \item Population structures such as age-layered population structures (Age-fitness Pareto Optimization~\cite{Schmidt2010}, Eureqa~\cite{Schmidt2009});
    \item $\epsilon$-lexicase selection~\cite{lacava2016epsilonlexicase};
    \item Quality-diversity optimisation e.g. using MAP-elites (Diversified Residual SR~\cite{Ikeda2026}).
\end{enumerate}

Single-objective approaches require combining training error and model complexity to produce a ranking among expressions. Typically, a hyperparameter is required that the users have to set, which can be difficult without prior knowledge or may require cross-validation. The MDL framework mentioned above is attractive as it does not require this. In principle, the single-objective approach is attractive because it directs computational effort towards improving solution candidates based on the selected accuracy/complexity trade-off. A complexity penalty, however, can also limit the search capabilities of \gls{gp} especially if the limit is too strong, leading to premature convergence to underfit models~\cite{Kronberger2026}. 

The typical argument for using multi-objective accuracy/length optimisation is that it produces a Pareto front and allows users to choose a satisfactory model from multiple alternatives. More importantly, however, it can be viewed as a diversity preservation or niching mechanism. Solution candidates only compete against other candidates in the same length bin which means that short underfit and long overfit expressions are all kept in the population. Recombination over different length bins means that short, well-fitting expressions can be extended with subexpressions taken from longer and more accurate expressions. 

However, multi-objective evolutionary algorithms, for example using the non-dominated sorting algorithm (NSGA-II)~\cite{Deb2002} or extended variants, aim to cover the full set of non-dominated solution candidates spanning all objectives. NSGA-II integrates crowding distance into the selection criterion. From the point of view of \gls{sr}, this is arguably not necessary, because it potentially wastes computational resources by trying to improve long models which may already overfit anyway. 
Instead, the multi-objective search should be guided towards the knee of the front (e.g. \cite{Branke2001,Branke2004}). 
The difficulty is in detecting the Pareto front knee dynamically. 

Another issue in multi-objective optimization is that the first Pareto front could hide preferable solutions that have just slightly worse objective values than the Pareto-optimal solutions. This is especially relevant when the model-selection criterion is different from the search drivers. 

When using training error as objective it could can be beneficial to limit the precision, as in the presence of noise, relatively small differences in training errors are irrelevant. The number of solution candidates in the population with equal objective values should be monitored.  

\subsection*{Relevant developments in the GP/SR research} 
Since full coverage of the Pareto front is not strictly necessary, alternating tournaments or Pareto tournaments can be an interesting option in handling multiple objectives and have been used, especially in combination with functional complexity schemes~\cite{Kotanchek2007,Haut2025,Haut2026}.

The description length~(DL) of an expression can be considered a joint measure of error and complexity and is used as a model selection criterion in modern SR~\cite[e.g.]{bartlett_exhaustive_2024}.
However, using the selection criterion directly as the search objective is not a simple remedy either: 
Kronberger et al.~\cite{Kronberger2026} found that using the DL as a single-objective fitness measure led to premature convergence to oversimplified models, whereas multi-objective search over error and complexity, followed by DL-based selection, improved the performance on the test set.

\section{Conclusions}
Symbolic regression with genetic programming is commonly driven by two measures, training error and expression complexity, and its success in benchmark studies is often judged by a different measure, i.e., whether the data-generating function has been recovered. 
In this paper, we argued that these search drivers are not well aligned with the goal of symbolic recovery.
Various results in the literature, as well as logical reasoning, let us assume that the way error and complexity are currently measured and combined may misguide the search.

The conventional measures used in symbolic regression do not necessarily provide effective guidance for evolutionary search and may even direct it away from the intended outcome. In particular, the notion of expression complexity remains insufficiently defined, with different measures reflecting different assumptions about the representation and properties of symbolic expressions
: the same function can receive vastly different scores depending on its algebraic form, the arity of its operators, the use of modularity, as well as the primitive set and high-level primitives, which can hide substantial complexity while introducing prior knowledge into the search. 
We drew a parallel to black-box complexity, which illustrates that the measured complexity is a property of an expression \textit{together with} the framework in which it is measured. 
Finally, we argued that the search is influenced by how both objectives are combined: multi-objective search acts as a diversity-preserving mechanism, but explores regions of the front that are irrelevant for symbolic recovery, whereas strong complexity penalties can lead to premature convergence.
We argue that greater awareness of these limitations is needed, especially when model selection criteria are also used to drive the search.

The problems discussed in this paper are unlikely to be resolved completely, given the computational complexity or undecidability of some underlying questions.
Throughout this paper, we presented recent developments in the literature that target some of the raised problems, such as equality graphs, description-length-based selection, constraints derived from domain knowledge, uncertainty quantification, and benchmarks that explicitly evaluate recovery.
These approaches address parts of the concerns, but the criteria that drive the search remain only proxies for symbolic recovery. 
We therefore believe that the field needs to reassess several widespread assumptions: 
that node count is an adequate measure of complexity, that the most accurate expression on the available data is the most likely to be correct, or that a fixed rule for selecting from the final Pareto front is sufficient. 
Rather than seeking universally applicable solutions, research should investigate the consequences of different assumptions and design choices.

Current benchmarking practices are insufficient for addressing many of the raised concerns. 
In particular, systematic investigations of how primitive sets influence algorithm behaviour and performance, including ablation studies, are relatively uncommon. 
More informative benchmarking could help distinguish the contributions of search algorithms from those of the representations and prior knowledge provided to them. 
Such investigations could also support the development of evidence-based recommendations for practitioners, which remain relatively scarce in GP despite its extensive literature.

We believe that the perspective presented in this paper opens several fruitful directions for future research. These include reconsidering the measures used to guide search, investigating the interactions between problems and algorithms, developing more informative benchmarking methodologies and establishing clearer principles for evaluating symbolic regression methods. Addressing these questions could contribute not only to more effective algorithms, but also to a better understanding of their behaviour, strengths and limitations.

\section*{Acknowledgements}
One of the authors regrets the choice of British English for the manuscript and suffered tremendously during paper writing.

\subsection*{Statement of contributions} 
A.K.: wrote parts of the paper, revised the paper, supervised the work. 
G.K.: wrote part of the first draft, revised the paper. 
F.OdF.: wrote parts of the paper, revised the paper. 
J.R.: wrote parts of the paper, revised the paper. 
A.T.: wrote parts of the paper, revised the paper. 
C.Z.: wrote parts of the paper, revised the paper. 
All authors approved the final version and take full responsibility for its content.

\subsection*{Use of AI tools}
Claude Opus 5.5 (accessed in November 2026) was used to perform a part of the literature search and to improve syntax and readability of the text.
The authors checked and edited all AI-generated content. No AI tool was used to generate results / analyse data / produce references.

\bibliographystyle{splncs04}
\bibliography{bibliography.bib}
\end{document}